\documentclass[10pt,a4paper]{scrartcl}

\usepackage{latexsym}
\usepackage{amssymb}
\usepackage[nonamelimits]{amsmath}
\usepackage{amsthm}
\usepackage[authoryear, round]{natbib}
\usepackage{url}
\usepackage{paralist}
\usepackage{xcolor}

\usepackage{ifpdf}
\ifpdf
   \usepackage[pdftex]{graphicx}
   \usepackage[pdftex,
              pdftitle={Probing the DistPFN methods for mitigating label shift},
               pdfsubject={Machine learning, distribution shift, dataset shift, label shift, replication study},
               pdfkeywords={},
               pdfauthor={Dirk Tasche},
               pdfstartview=FitR,
               breaklinks=true,
               colorlinks=true,
               citecolor=teal,
               linkcolor=magenta,
               urlcolor=olive]{hyperref}
\else
   \usepackage[dvips]{graphicx}
   \usepackage{hyperref}
   \usepackage{rotating}
\fi

\usepackage[backgroundcolor=orange!30]{todonotes}
\setuptodonotes{inline, backgroundcolor=orange!30}

\newtheorem{theorem}{Theorem}[section]

\newtheorem{remark}[theorem]{Remark}

\newtheorem{proposition}[theorem]{Proposition}
\newtheorem{definition}[theorem]{Definition}
\newtheorem{corollary}[theorem]{Corollary}

\numberwithin{equation}{section}

\renewcommand{\hbar}{\overline{h}}

\title{Probing the DistPFN methods for mitigating label shift}

\author{%
Dirk Tasche\thanks{Centre for Business Mathematics and Informatics, North-West University, South
Africa\\ 
E-mail: dirk.tasche@gmx.net}
}

\date{}

\begin{document}

\maketitle

\begin{abstract}
In the ICML 2026 paper `Mitigating Label Shift in Tabular In-Context Learning
via Test-Time Posterior Adjustment', the methods DistPFN and DistPFN-T 
were proposed for mitigating the effect of label shift on the predictions
of posterior class probabilities
by tabular foundation and other models. Both methods combine the estimation
of prior class probabilities for the test dataset with an application
of the posterior correction formula for label shift to the estimates
of the training posterior class probabilities. The ICML 2026 paper claimed 
that posterior estimates adjusted with DistPFN or DistPFN-T 
performed almost as well in terms of achieved accuracy on test datasets
as an oracle adjustment method based on the true test prior class 
probabilities. In addition, DistPFN and DistPFN-T were claimed to perform
better than adjustments based on estimates of test prior class probabilities with
the EM (expectation maximisation) algorithm. In my note, I probe the validity
of these claims.
\end{abstract}

\section{Introduction}
\label{se:intro}

In a paper presented at ICML 2026 \citep{LeeMitigatingLabelShift2026}, the methods DistPFN and DistPFN-T 
were proposed for mitigating the effect of label shift on the predictions
of posterior class probabilities
by tabular foundation and other models. \citet[][Section~1]{LeeMitigatingLabelShift2026} noted: 
``We identify an overlooked limitation of TabPFN under label shift, where it becomes biased toward the majority
class in the training dataset, leading to severe performance
degradation as the shift increases.'' The purpose of \citeauthor{LeeMitigatingLabelShift2026}'s paper 
then was to ``propose DistPFN, 
a novel and simple test-time adaptation method that adjusts TabPFN's output distribution
based on the ratio between the posterior and the prior''. Moreover, the paper introduced 
``DistPFN-T, which extends this approach by applying temperature scaling to adaptively control the 
strength of adjustment according to the distributional mismatch between the prior and the posterior''.

Both DistPFN and DistPFN-T combine in a two-step procedure the estimation
of prior class probabilities for the test dataset (class distribution estimation or quantification\footnote{%
See~\citet{esuli2023learning} for a recent overview of quantification methods.}) with an application
of the posterior correction formula for label shift \citep[][Section~2.2]{saerens2002adjusting} to the estimates
of the training posterior class probabilities. 
See Section~\ref{se:DistPFN} below for details.

\citet[][Section~1]{LeeMitigatingLabelShift2026} also stated: ``We present extensive evaluations on over 250 
classification datasets, demonstrating that our methods significantly
improve the performance of various TabPFN-based models under label shift, surpassing baseline methods and
achieving state-of-the-art (SoTA) performance''. These evaluations focussed on accuracy as the performance measure.
Only in Table~14 of \citet{LeeMitigatingLabelShift2026} also results for ECE (expected credit loss) and precision
were reported. \citet{LeeMitigatingLabelShift2026} ran EM-based estimation 
\citep{saerens2002adjusting}, black-box estimation \citep{pmlr-v80-lipton18a}
and `DistPFN-Oracle' (with known true test prior class probabilities) to obtain benchmarks for the 
DistPFN and DistPFN-T methods. Remarkably, \citet[][Table~7]{LeeMitigatingLabelShift2026} recorded the performance
of DistPFN-T in terms of accuracy as almost as good as the performance of DistPFN-Oracle.

A close inspection of the theoretical description and justification of DistPFN and DistPFN-T in Sections~4.2 and
4.3 as well as Appendix~D of \citet{LeeMitigatingLabelShift2026} raised questions about their suitability
for mitigating the effects of label shift on the output of tabular foundation models (TFM) and other models,
see Section~\ref{se:DistPFN} below.

To throw light on potential issues with the suitability of DistPFN and DistPFN-T for mitigating label shift,
I conducted a replication study of some evaluations of \citet{LeeMitigatingLabelShift2026}. 
In order to facilitate clear conclusions, the experiment was simulation-based with a setting where
the training distributions, the label-shifted test distributions and all 
ground-truth posterior class probabilities were completely known.
The results of the experiment do not support the claim that the performances of DistPFN or DistPFN-T
are comparable or even superior to the performances of methods based on proper class distribution estimation methods
or the oracle method. I argue that the findings of \citet{LeeMitigatingLabelShift2026}
are untenable due to a flawed experimental design that was too much focussed on the effects of
class imbalance in the training datasets and did not sufficiently cover scenarios with
strong label shift.

This note is organised as follows:
\begin{itemize}
\item In Section~\ref{se:setting}, the setting of \citet{LeeMitigatingLabelShift2026} 
and this note is introduced.
\item In Section~\ref{se:DistPFN}, the adaptation methods DistPFN and DistPFN-T proposed by 
\citet{LeeMitigatingLabelShift2026} are presented and contextualised in the literature on 
label shift adaptation.
\item In Section~\ref{se:experiment}, the replication study for probing the claims made
in \citet{LeeMitigatingLabelShift2026} is described and its results are discussed (Section~\ref{se:discuss}).
\item The note concludes with a summary of its findings in Section~\ref{se:conclusions}.
\end{itemize}

In an aside, \citet[][Section~1]{LeeMitigatingLabelShift2026} alluded to a connection between 
majority-class bias due to imperfect training of a model and the effects of label shift
on its performance on a test dataset: ``We observe that
TabPFN tends to overfit to the majority class in the training
dataset (i.e., majority-class bias), resulting in poor performance when the class distribution 
in the test dataset differs. As shown in Table~1 and Figure~1 [of
\citet{LeeMitigatingLabelShift2026}], TabPFN-v2 \citep{hollmann2025accurate} exhibits a strong majority-class
bias, making incorrect predictions even when trained and
tested on the same dataset.'' \citet[][Section~I]{mcdowell2026correcting} made a similar statement:
``While PFNs [prior-data fitted networks] achieve state of the art performance on tabular
classification, like most classification models, they perform
poorly on class-imbalanced data, where some classes are vastly
more prevalent than others''. 

These statements are discussed and contextualised in Appendices~\ref{se:dominance} and \ref{se:between} below.

\section{General setting and prediction task}
\label{se:setting}

Like \citet{LeeMitigatingLabelShift2026}, I assume that there is a training dataset $\mathcal{D}_{\mathrm{train}} =
\{(x_i, y_i): i = 1, \ldots, N_{\mathrm{train}}\}$ of feature observations $x_i \in \mathcal{X}$ and
class (or label) observations $y_i \in \mathcal{Y}_C = \{0, 1, \ldots, C\}$. A test dataset 
$\mathcal{D}_{\mathrm{test}} = \{x'_j: j = 1, \ldots, N_{\mathrm{test}}\}$ of feature observations 
$x'_j \in \mathcal{X}$ is also given.

$\mathcal{D}_{\mathrm{train}}$ is interpreted as a set of i.i.d.\ (independent identically distributed) realisations
from a training probability distribution $P=P_{(X,Y)}$ of a pair of a feature variable $X$ with values in $\mathcal{X}$ 
and a class variable $Y$ with values in $\mathcal{Y}_C$.
$\mathcal{D}_{\mathrm{test}}$ is interpreted as a set of i.i.d.~realisations of the feature variable $X$ under
a test distribution $Q=Q_{(X,Y)}$ while no class observations made under $Q$ are available. 

In the following, the unconditional class probabilities $P[Y=y]$ and $Q[Y=y]$ are 
called \emph{prior class probabilities}. Similarly, the class probabilities $P[Y=y\,|\,X]$ and $Q[Y=y\,|\,X]$
conditioned on the feature variable $X$ are called \emph{posterior class probabilities}.

\subsection{Classification}
\label{se:classification}

The classification task is to predict class labels $y'_j$, $j = 1, \ldots, N_{\mathrm{test}}$, for
the feature observations in the test dataset, exploiting as much as possible the information from 
$\mathcal{D}_{\mathrm{train}}$. At population level, the task may be phrased as
inferring the full test distribution $Q_{(X,Y)}$ from the test feature distribution $Q_X$ and the
joint training distribution $P$ when there is the possibility of \emph{distribution shift} between
$Q$ and $P$, i.e.\ it holds that $Q \neq P$. 
Equivalently, the problem may be stated as inferring the test posterior class probabilities $Q[Y=y\,|\,X]$,
$y \in \mathcal{Y}_C$, from $Q_X$ and $P$. 
In the case of  $Q \neq P$, this variant of prediction for classification is often presented in the 
literature as an example of \emph{semi-supervised learning}.

One reason why posterior class probabilities are of interest is that they give rise 
to Bayes classifiers (optimal classifiers) as described in the following proposition.

\begin{proposition}\label{pr:Bayes}
The \emph{Bayes classifer} $B_P:\mathcal{X} \to \mathcal{Y}_C$ defined by
$B_P(X) = \arg\max_{y\in\mathcal{Y}_C} P[Y=y\,|\,X]$ is optimal in the sense that
\begin{equation}\label{eq:Bayes}
P[B_P(X) = Y] \ = \ \max\limits_{K:\mathcal{X} \to \mathcal{Y}_C} P[K(X) = Y].
\end{equation}
\end{proposition}
Proposition~\ref{pr:Bayes} is a fundamental result for classification, see 
e.g.~\citet[][Section~2.4]{hastie2009elements}.
For any \emph{crisp classifier} $K:\mathcal{X} \to \mathcal{Y}_C$, the probability $P[K(X)=Y]$ that the label $Y$ is 
correctly predicted by $K(X)$ is called the \emph{accuracy} of $K(X)$. Hence the Bayes classifier 
$B_P(X)$ maximises the accuracy under $P$ for the task to predict the class label $Y$ based on the information provided
by the features $X$.
Observe that by comparison with the constant classifiers $K_y(X) = y$, $y\in\mathcal{Y}_C$, it follows that
\begin{equation}\label{eq:lower}
P[B_P(X) = Y] \ \ge \ \max\limits_{y \in \mathcal{Y}_C} P[Y=y].
\end{equation}
\eqref{eq:lower} provides a simple criterion for finding a classifier to be sub-optimal.

In the case of binary classification, i.e.~$\mathcal{Y}_C = \{0, 1\}$, thanks to 
$P[Y=0\,|\,X] = 1 - P[Y=1\,|\,X]$ the Bayes classifier can be represented as
\begin{equation}\label{eq:BayesClassifier}
B_P(X) \ = \ \begin{cases}
1, & \text{if} \ P[Y=1\,|\,X] > 1/2\\
0, & \text{if} \ P[Y=1\,|\,X] \le 1/2.
\end{cases}
\end{equation}

In the past, the potential of Proposition~\ref{pr:Bayes} for practical applications was limited due
to the difficulty to obtain sufficiently well-calibrated estimates of the posterior class probabilities.
However, for a couple of years the popularity of Bayes classifiers based on posterior class probabilities has 
increased a lot thanks to the effectiveness of prior-data fitted networks (PFN) like TabPFN \citep{hollmann2025accurate}
in coming up with posterior predictive distributions. Empirical evidence for the effectiveness
of tabular foundation models more generally can be found for instance 
in Table~5 of \citet{LeeMitigatingLabelShift2026} where in the `without shift' column
the accuracies achieved with the TFMs exceed the accuracies of a wide selection of non-TFM classification methods.
Given the superior performance of TFMs, in the experiment conducted in Section~\ref{se:experiment} below, 
I did not study the behaviour
of a computationally demanding TFM but of a Bayes classifier that is exactly known thanks to the model assumptions
and easy to compute.

\subsection{Adjusting the posterior probabilities for label shift}
\label{se:adjusting}

In general, the joint test distribution $Q_{(X,Y)}$ is not uniquely determined by the test feature 
distribution $Q_X$ and the training distribution $P$. 
A common approach to compel uniqueness (also called identifiability in the 
literature) of $Q$ is to make assumptions about invariants between the training distributions $P$ and $Q$.
Popular assumptions are covariate shift \citep{shimodaira2000improving, MorenoTorres2012521} and
label shift \citep{pmlr-v80-lipton18a}.

Under covariate shift, the posterior class probabilities are the same under the training and test
distributions, i.e.\ it holds that $Q[Y=y\,|\,X] = P[Y=y\,|\,X]$, $y \in \mathcal{Y}_C$.
\citet{LeeMitigatingLabelShift2026} studied the case of label shift 
in the sense of the following definition.

\begin{definition}\label{de:LS}
Let $P$ and $Q$ be two joint distributions of a pair $(X,Y)$ of a feature variable $X$ with values in $\mathcal{X}$
and a label variable $Y$ with values in $\mathcal{Y}_C$. Suppose that $Q[Y=y]  > 0$ implies $P[Y=y]  > 0$ for all
$y\in \mathcal{Y}_C$. Then $Q$ is related to $P$ through \emph{label shift} if it holds that 
\begin{equation}\label{eq:Ls}
P[X\in M\,|\,Y=y] \ =\  Q[X\in M\,|\,Y=y]
\end{equation}
for all $y\in \mathcal{Y}_C$ with $Q[Y=y]  > 0$ and all measurable subsets $M$ of $\mathcal{X}$.
\end{definition}
The term `label shift' was introducted by \citet{pmlr-v80-lipton18a} for the already existing notion of
prior probability shift \citep{storkey2009training, MorenoTorres2012521}.
This type of distribution shift is also known as \emph{target shift}
\citep{Zhang:2013:TargetShift} and \emph{global shift}
\citep{hofer2013drift}. 

Under label shift as in 
Definition~\ref{de:LS}, according to the posterior correction formula of 
\citet[][Eq.~(2.4)]{saerens2002adjusting}, the posterior class probabilities under $P$ and $Q$ are related 
as follows:
\begin{equation}\label{eq:correct}
Q[Y=y\,|\,X] \ =\ \frac{\frac{q_y}{p_y}\,P[Y=y\,|\,X]}
{\sum_{z=0}^C \frac{q_z}{p_z}\,P[Y=z\,|\,X]}, \quad y \in \mathcal{Y}_C,
\end{equation}
with $p_y = P[Y=y]$, $q_y = Q[Y=y]$, $y \in \mathcal{Y}_C$.

\eqref{eq:correct} suggests the following two-step approach to adjust for label shift 
in the semi-supervised setting described above\citep[][Section~2.2]{saerens2002adjusting}:
\begin{enumerate}[1)]
\item\label{it:quant} Estimate or guess the prior class probabilities of the test distribution.
\item Use \eqref{eq:correct} to transform the training posterior class probabilities into test posterior class 
probabilities.
\end{enumerate}

\section{The DistPFN and DistPFN-T methods for label shift adaptation}
\label{se:DistPFN}

In this section, I discuss the population versions of the methods DistPFN and DistPFN-T
proposed by \citet{LeeMitigatingLabelShift2026}. \citeauthor{LeeMitigatingLabelShift2026}
defined\footnote{%
Equations (3), (4) and Algorithm~1 of \citet{LeeMitigatingLabelShift2026} are misleading
because in these equations the term $\hat{p}_{\mathrm{TabPFN}}(y)$ denotes both 
the training posterior class probability evaluated for a single test sample and the average
of the training posterior class probability evaluated on the test dataset. 
\citet[][Appendix~D.2]{LeeMitigatingLabelShift2026} and the code section `How to use?'
on  \href{https://github.com/seunghan96/DistPFN}{https://github.com/seunghan96/DistPFN}
clarify how to correct Equations (3) and (4).} DistPFN in Section~4.2 and Appendix~D.2. 
DistPFN-T is defined in Section~4.3 of \citet{LeeMitigatingLabelShift2026}.

\begin{subequations}
\paragraph{DistPFN.} In the notation of Section~\ref{se:setting} above, DistPFN 
can described by the following specification 
of the two-step procedure presented in Section~\ref{se:adjusting}:
\begin{enumerate}[1)]
\item Compute  for all $y\in\mathcal{Y}_C$
\begin{equation}\label{eq:qhat}
\widehat{q}_y \ =\ E_P\bigl[P[Y=y\,|\,X]\bigr].
\end{equation}
\item Compute for all $y\in\mathcal{Y}_C$
\begin{equation}\label{eq:DistPFN}
\widehat{Q}[Y=y\,|\,X] \ =\ \frac{\frac{\widehat{q}_y}{p_y}\,P[Y=y\,|\,X]}
{\sum_{z=0}^C \frac{\widehat{q}_z}{p_z}\,P[Y=z\,|\,X]}, 
\end{equation}
with $p_y = P[Y=y]$.
\end{enumerate}
\end{subequations}

To motivate \eqref{eq:DistPFN}, \citet[][Section~4.2]{LeeMitigatingLabelShift2026} wrote: 
``This adjustment down-weights
the influence of the training prior and instead emphasizes
the model’s own prediction at test time, without requiring
any modification to the model architecture or parameters''. 
Actually, \eqref{eq:qhat} is well-known as the `probability estimation \& average' 
method \citep{bella2010quantification} and was highlighted as class prior estimator
under covariate shift \citep{tasche2014exact}. Inequality~(13) of \citet{tasche2014exact}
implies that in the binary case $C=1$ the estimator $\widehat{q}_1$ over- or underestimates the true test prior
probability $q_1$ as long as $Y$ cannot be predicted perfectly under the training distribution $P$.

\eqref{eq:DistPFN} can be interpreted
as the second interim estimate of the test posterior class probabilities resulting
from the EM-algorithm of \citet[][Eq.~(2.9)]{saerens2002adjusting}.
\citet[][Section~4.2]{LeeMitigatingLabelShift2026} acknowledged the insufficiency
of DistPFN to fully compensate for label shift: ``We note that this [i.e.~\eqref{eq:DistPFN} above] 
constitutes a partial correction rather than a full one''. 

\begin{subequations}
\paragraph{DistPFN-T.} In the notation of Section~\ref{se:setting} above, DistPFN-T 
can described by the following specification 
of the two-step procedure presented in Section~\ref{se:adjusting}:
\begin{enumerate}[1)]
\item Compute for all $y\in\mathcal{Y}_C$
\begin{equation}\label{eq:qtilde}
\widetilde{q}_y \ = \ \frac{\exp(\widehat{q}_y / \tau)}
{\sum_{z=1}^C \exp(\widehat{q}_z / \tau)},
\end{equation}
with $\widehat{q}_y$, $y\in\mathcal{Y}_C$, defined in \eqref{eq:qhat} and  $\tau$ chosen as the cross-entropy 
of $(\widehat{q}_z)_{z\in\mathcal{Y}_C}$ and $p_z = P[Y=z]$, $z\in\mathcal{Y}_C$, i.e.\footnote{%
See the Python script `eval$\_$TABPFN$\_$shift$\_$O.py' at 
\href{https://github.com/seunghan96/DistPFN}{https://github.com/seunghan96/DistPFN}
for the exact definition of cross-entropy used by \citet{LeeMitigatingLabelShift2026}.}
\begin{equation}\label{eq:CE}
\tau \ = \ - \sum_{z=1}^C \widehat{q}_z\,\log\bigl(p_z\bigr).
\end{equation}
\item Compute for all $y\in\mathcal{Y}_C$
\begin{equation}\label{eq:DistPFNT}
\widetilde{Q}[Y=y\,|\,X] \ =\ \frac{\frac{\widetilde{q}_y}{p_y}\,P[Y=y\,|\,X]}
{\sum_{z=0}^C \frac{\widetilde{q}_z}{p_z}\,P[Y=z\,|\,X]}. 
\end{equation}
\end{enumerate}
\end{subequations}
\citet{LeeMitigatingLabelShift2026} proposed DistPFN-T ``to make posterior adjustment more adaptive to the
discrepancy between the training and the test dataset''. \citet[][Table~4]{LeeMitigatingLabelShift2026} tried to
illustrate the intuition for DistPFN-T with a numerical example. Unfortunately, it is unclear if
the numbers presented in the rows labelled `TabPFN', `+ DistPFN' and `+ DistPFN-T' refer to
posterior class probability estimates or averages of posterior class probability estimates such that
the example remains somewhat inconclusive. 

Closer inspection of \eqref{eq:qtilde}  and \eqref{eq:CE} shows that $\widetilde{q}_y \to 1/C$ for all
$y \in \mathcal{Y}_C$ as soon as any of the training prior probabilities becomes small, i.e.\
$p_z \to 0$ for any $z \in \mathcal{Y}_C$. This observation suggests a tendency of DistPFN-T to counterbalance
estimates $\widehat{q}_y$ close to $0$, without necessarily improving the approximation of the true
test prior class probabilities.

\section{Replication study}
\label{se:experiment}

Table~7 of \citet{LeeMitigatingLabelShift2026} suggests that for label shift adaptation 
the methods DistPFN and DistPFN-T perform almost as
well as DistPFN-Oracle where in \eqref{eq:DistPFN} above the estimates $\widehat{q}_y$ are replaced 
with the true test prior class probabilities $q_y$. \citet{LeeMitigatingLabelShift2026} commented on this
observation as ``indicating that our methods achieve performance close to the oracle''. With regard to 
`EM-based Estimation' \citep{saerens2002adjusting} and `Black Box Estimation' \citep{pmlr-v80-lipton18a}, 
Table~8 of \citet{LeeMitigatingLabelShift2026}, in \citeauthor{LeeMitigatingLabelShift2026}'s words, 
``demonstrates that our method outperforms these approaches without requiring estimation of the test prior''. 
Both of these claims appear unconvincing because there is no obvious reason why the prior probability estimators 
\eqref{eq:qhat} and \eqref{eq:qtilde} used in DistPFN and DistPFN-t should be more effective than 
the EM and Black-Box estimators and even be almost perfect.

To probe \citeauthor{LeeMitigatingLabelShift2026}'s claims, I conducted a Monte Carlo simulation
experiment that allowed for full knowledge of the ground truth. More specifically the modifications
of the experiment compared to the experiments in \citet{LeeMitigatingLabelShift2026} are as follows:
\begin{itemize}
\item There are only two classes, i.e.\ $C=1$ in the setting of Section~\ref{se:setting}.
\item There are two test distributions: One is the basis for a `weak shift scenario' while the other
is used to generate a `strong shift scenario'. See Remark~\ref{rm:scenarios} below.
\item The two test distributions are each coupled with eight corresponding training distributions: 
One distribution equals the test distribution; six distributions correspond to the six label shift
scenarios in Table~5 of \citet{LeeMitigatingLabelShift2026}; one distribution is in-between
the test distribution and the balanced training distribution, through the choice $\beta = -0.5$.
\item I chose a binormal model with univariate normal conditional feature distributions with equal variances because 
then the true posterior class probabilities are known and
can be conveniently and fast estimated with logistic regression, thus eliminating the need for a computationally
expensive tabular foundation model.
\item Like \citet{LeeMitigatingLabelShift2026}, I report the accuracy achieved on the test dataset with 
the adapted training posterior class probability estimates. Instead of ECE (expected calibration error), 
I can report the true calibration error \citep[TCE,][]{roelofs2022CalError} 
since the true population posterior class probabilities are known.
\item The Black Box Estimator of \citet{pmlr-v80-lipton18a} is implemented as Adjusted Count 
\citep[AC,][]{forman2008quantifying}. Thanks to the choice of a one-dimensional feature variable, 
the expectation maximisation (EM) algorithm of \citet{saerens2002adjusting} can be implemented efficiently
as a maximum likelihood estimator \citep[MLE,][Appendix~A.2.3]{tasche2019confidence}.
\end{itemize}

\subsection{The binormal model with equal variances}
\label{se:binormal}

The binormal model I considered is comparable to the model described in Section~3 of \citet{tasche2016quantification}.
Each of the two scenarios was specified through the following details:
\begin{subequations}
\begin{itemize}
\item A test distribution $Q$ is defined by specifying the marginal distribution of 
$Y$ with $Q[Y=1] = q \in (0,1)$, 
     and defining the conditional distribution of $X$ given $Y$ as normal distributions 
     with equal variances:
\begin{equation}\label{eq:CondNormal}
\begin{split}
    Q[X \in \cdot\,|\,Y=1] & = \mathcal{N}(\mu_1, \sigma),\\
    Q[X \in \cdot\,|\,Y=0] & = \mathcal{N}(\mu_0, \sigma). 
\end{split}
\end{equation}
    In \eqref{eq:CondNormal}, I assume that $\mu_0 < \mu_1$ and $\sigma > 0$. 
    \eqref{eq:CondNormal} implies that the
    distribution of $X$ is given by a mixture of normal distributions\footnote{%
    $\Phi$ denotes the standard normal distribution function $\Phi(x) = \frac{1}{\sqrt{2\,\pi}} \int_{-\infty}^x 
    e^{-\,y^2/2}\,d y$.}
\begin{equation*}
Q[X \le x] \ =\ q\,\Phi\left(\frac{x-\mu_1}{\sigma}\right) +
    (1-q)\,\Phi\left(\frac{x-\mu_0}{\sigma}\right), \quad x \in \mathbb{R}.
\end{equation*}
\item The posterior probability $Q[Y=1\,|\,X]$ in this setting is given by
\begin{equation}\label{eq:Qpost}
    Q[Y=1\,|\,X=x] \  = \ \frac{1}{1 + \exp(a\,X + b)},
\end{equation}
with $a = \frac{\mu_0-\mu_1}{\sigma^2} < 0$ and $b = 
	\frac{\mu_1^2-\mu_0^2}{2\,\sigma^2} + \log\left(\frac{1-q}{q}\right)$.
\item The training distributions $P_\beta$ to which $Q$ is related through label shift are
defined analogously Section~4.4 of \citet{LeeMitigatingLabelShift2026} with
\begin{equation}\label{eq:Ptrain}
\begin{split}
P_\beta[X \in \cdot\,|\,Y=y] & = \mathcal{N}(\mu_y, \sigma), \quad y \in \{0,1\},\\
p_\beta & = \frac{q^{-\beta}}{q^{-\beta} + (1-q)^{-\beta}},\\
P_\beta[Y=1] & = p_\beta,\\
P_\beta[X \le x] &  = p_\beta\,\Phi\left(\frac{x-\mu_1}{\sigma}\right) +
    (1-p_\beta)\,\Phi\left(\frac{x-\mu_0}{\sigma}\right), \quad x \in \mathbb{R}.
\end{split}
\end{equation}
\end{itemize}
\end{subequations}

\begin{subequations}
The scenario \emph{weak shift} is specified by setting $q = 0.45$. The scenario \emph{strong shift}
is specified by setting $q = 0.2$. All other settings in the model are the same for both 
scenarios.
Specifically, calculations are performed with the following selection of the remaining model parameters:
\begin{itemize}
\item For the class-conditional distributions of $Q$ in \eqref{eq:CondNormal} and 
$P_\beta$ in \eqref{eq:Ptrain}:
\begin{equation}\label{eq:par}
\mu_0=0,\quad \mu_1=1.5,\quad \sigma=1
\end{equation}
\item For the training distributions $P_\beta$ in \eqref{eq:Ptrain}:
\begin{equation}
\beta\ \in\ \{-1, -0.5, 0, 0.1, 0.5, 1, 2, 5\}.
\end{equation}
\end{itemize}
\end{subequations}
Note that $P_{-1} = Q$, $p_0=P_0[Y=1] = 1/2 = P_0[Y=0]$
and that $p_\beta$ strictly increases with $\beta$ for $q < 1/2$. 
Moreover, the feature $X$ explains the label $Y$ moderately well as suggested by
its related area under the curve $AUC = \Phi\left(\frac{\mu_1 - \mu_0}{2\,\sigma}\right) = 0.8556$ which
does not depend on the prior class probabilities and hence is the same under both scenarios.

\begin{remark}[Weak vs.~strong shift scenario] \label{rm:scenarios}
\emph{By design of the `Unadapted' adaptation method (see below), 
Table~\ref{tab:qweak} and Table~\ref{tab:qstrong} show in the row `Unadapted' under the headings 
`Shift 1' to `Shift 7' the training prior class probabilities $p_\beta$ that are combined with the 
test positive class probabilities $q=0.45$ and $q=0.2$ to generate the weak and strong shift 
scenarios. Accordingly, under the weak shift scenario, 
the test-training prior class probability ratios $\frac{q}{p_\beta}$
for class $1$ range from $0.615$ to $0.9476$ and the 
test-training prior class probability ratios $\frac{1-q}{1-p_\beta}$
for class $0$ range from $1.0474$ to $2.0499$. Under the strong shift scenario the corresponding ranges
are $0.2002$ to $0.6001$ for class $1$ and $1.199$ to $800$ for class $0$. Accordingly, the relative changes of
the prior class probabilities are much greater under the strong shift scenario than under the
weak shift scenario, thus justifying the naming of the scenarios.
}\hfill \qed
\end{remark}

\begin{table}[ht]
\centering
\caption{Weak shift scenario: Target prior class probabilities. Test population prior positive class
probability: $q=0.45$.
Unlabelled rows show the average absolute deviation of the value in the previous row from $q$.} 
\label{tab:qweak}
\begin{tabular}{|l|r|r|r|r|r|r|r|r|}
  \hline
 & No shift & Shift 1 & Shift 2 & Shift 3 & Shift 4 & Shift 5 & Shift 6 & Shift 7 \\ 
  \hline
$\qquad \beta =$  & -1.0000 & -0.5000 & 0.0000 & 0.1000 & 0.5000 & 1.0000 & 2.0000 & 5.0000 \\ 
   \hline\hline
Unadapted & 0.4500 & 0.4750 & 0.5000 & 0.5060 & 0.5260 & 0.5500 & 0.6000 & 0.7320 \\ 
   \hline
 & 0.0000 & 0.0250 & 0.0500 & 0.0560 & 0.0760 & 0.1000 & 0.1500 & 0.2820 \\ 
   \hline
DistPFN & 0.4497 & 0.4631 & 0.4800 & 0.4850 & 0.4989 & 0.5095 & 0.5427 & 0.6335 \\ 
   \hline
 & 0.0100 & 0.0162 & 0.0300 & 0.0350 & 0.0489 & 0.0595 & 0.0927 & 0.1835 \\ 
   \hline
DistPFN-T & 0.4635 & 0.4733 & 0.4856 & 0.4892 & 0.4992 & 0.5068 & 0.5307 & 0.5970 \\ 
   \hline
 & 0.0140 & 0.0233 & 0.0356 & 0.0392 & 0.0492 & 0.0568 & 0.0807 & 0.1470 \\ 
   \hline
AC & 0.4489 & 0.4425 & 0.4482 & 0.4532 & 0.4507 & 0.4459 & 0.4464 & 0.4435 \\ 
   \hline
 & 0.0317 & 0.0386 & 0.0245 & 0.0346 & 0.0323 & 0.0289 & 0.0300 & 0.0384 \\ 
   \hline
MLE & 0.4493 & 0.4431 & 0.4485 & 0.4513 & 0.4546 & 0.4431 & 0.4485 & 0.4510 \\ 
   \hline
 & 0.0260 & 0.0298 & 0.0228 & 0.0254 & 0.0258 & 0.0233 & 0.0261 & 0.0284 \\ 
   \hline
Oracle & 0.4500 & 0.4500 & 0.4500 & 0.4500 & 0.4500 & 0.4500 & 0.4500 & 0.4500 \\ 
   \hline
 & 0.0000 & 0.0000 & 0.0000 & 0.0000 & 0.0000 & 0.0000 & 0.0000 & 0.0000 \\ 
   \hline
\end{tabular}
\end{table}

\begin{table}[ht]
\centering
\caption{Strong shift scenario: Target prior class probabilities. Test population prior positive class
probability: $q=0.2$.
Unlabelled rows show the average absolute deviation of the value in the previous row from $q$.} 
\label{tab:qstrong}
\begin{tabular}{|l|r|r|r|r|r|r|r|r|}
  \hline
 & No shift & Shift 1 & Shift 2 & Shift 3 & Shift 4 & Shift 5 & Shift 6 & Shift 7 \\ 
  \hline
$\qquad \beta =$  & -1.0000 & -0.5000 & 0.0000 & 0.1000 & 0.5000 & 1.0000 & 2.0000 & 5.0000 \\ 
   \hline\hline
Unadapted & 0.2000 & 0.3340 & 0.5000 & 0.5350 & 0.6670 & 0.8000 & 0.9420 & 0.9900 \\ 
   \hline
 & 0.0000 & 0.1340 & 0.3000 & 0.3350 & 0.4670 & 0.6000 & 0.7420 & 0.7900 \\ 
   \hline
DistPFN & 0.2005 & 0.2834 & 0.3853 & 0.4048 & 0.4953 & 0.6094 & 0.8033 & 0.9441 \\ 
   \hline
 & 0.0073 & 0.0834 & 0.1853 & 0.2048 & 0.2953 & 0.4094 & 0.6033 & 0.7441 \\ 
   \hline
DistPFN-T & 0.2322 & 0.3275 & 0.4180 & 0.4333 & 0.4970 & 0.5712 & 0.7316 & 0.9601 \\ 
   \hline
 & 0.0322 & 0.1275 & 0.2180 & 0.2333 & 0.2970 & 0.3712 & 0.5316 & 0.7601 \\ 
   \hline
AC & 0.2056 & 0.1920 & 0.2005 & 0.1954 & 0.1808 & 0.1933 & 0.1843 & 0.1760 \\ 
   \hline
 & 0.0269 & 0.0223 & 0.0295 & 0.0311 & 0.0366 & 0.0724 & 0.1463 & 0.2960 \\ 
   \hline
MLE & 0.2018 & 0.1934 & 0.2015 & 0.2011 & 0.1976 & 0.2059 & 0.2046 & 0.1815 \\ 
   \hline
 & 0.0232 & 0.0191 & 0.0221 & 0.0217 & 0.0197 & 0.0266 & 0.0345 & 0.0676 \\ 
   \hline
Oracle & 0.2000 & 0.2000 & 0.2000 & 0.2000 & 0.2000 & 0.2000 & 0.2000 & 0.2000 \\ 
   \hline
 & 0.0000 & 0.0000 & 0.0000 & 0.0000 & 0.0000 & 0.0000 & 0.0000 & 0.0000 \\ 
   \hline
\end{tabular}
\end{table}

\subsection{Monte Carlo simulation and results}
\label{se:Monte}

For both the weak and the strong scenario, the following simulation experiment based on the model described in 
Section~\ref{se:binormal} was repeated $r = 25$ times:
\begin{itemize}
\item A test dataset $\mathcal{D}_{\mathrm{test}} =
\{(x'_i, y'_i): i = 1, \ldots, N_{\mathrm{test}}\}$ with $N_{\mathrm{test}} = 1000$ is generated i.i.d.\ according to 
distribution $Q$.
\item For each value of $\beta \in \{-1, -0.5, 0, 0.1, 0.5, 1, 2, 5\}$, independently of all the other datasets,
a training dataset $\mathcal{D}_{\mathrm{train}, \beta} =
\{(x_{i,\beta}, y_{i,\beta}): i = 1, \ldots, N_{\mathrm{train}}\}$ with $N_{\mathrm{train}} = 1000$ is 
generated\footnote{%
Like \citet{LeeMitigatingLabelShift2026} I deployed stratified sampling such
that the prior probabilities $q$ and $p_\beta$ respectively were exactly matched (up to rounding
errors) with the simulated class frequencies. In addition, like \citeauthor{LeeMitigatingLabelShift2026}  I
made sure that the simulated classes contained at least $10$ samples. This provision entails small
reductions of extreme prior probabilities like $0.999$.} 
i.i.d.\ according to distribution $P_\beta$.
\item On $\mathcal{D}_{\mathrm{train}, \beta}$, estimates $\widehat{P}_\beta[Y=1\,|\,X]$ of the
posterior positive class probabilities (by means of logistic regression)
and $\widehat{p}_\beta = 
\frac{1}{N_{\mathrm{train}}} \sum_{i=1}^{N_{\mathrm{train}}} \delta_1(y_{i,\beta})$ of the prior positive class
probabilities are calculated.
\item For each $\beta$, by each of the six adaptation methods Unadapted, DistPFN, DistPFN-T, AC/BB 
(Black Box Estimator as Adjusted Count), MLE/EM (maximum likelihood,
equivalent to EM algorithm) and Oracle, an estimate $\widehat{q}$ \emph{(target prior class probability)} 
of $q = Q[Y=1]$ is determined on
$\mathcal{D}_{\mathrm{test}}$:
\begin{itemize}
\item Unadapted: $\widehat{q}_{\mathrm{Unadapted}} = \widehat{p}_\beta$.
\item DistPFN: $\widehat{q}_{\mathrm{DistPFN}} = \frac{1}{N_{\mathrm{test}}} \sum_{j=1}^{N_{\mathrm{test}}} 
			\widehat{P}_\beta[Y=1\,|\,X=x'_j]$, cf.~\eqref{eq:qhat}.
\item DistPFN-T: $\widehat{q}_{\mathrm{DistPFN-T}} = \frac{\exp(\widehat{q}_{\mathrm{DistPFN}} / \widehat{\tau})}
{\exp(\widehat{q}_{\mathrm{DistPFN}} / \widehat{\tau}) + \exp((1-\widehat{q}_{\mathrm{DistPFN}}) / \widehat{\tau})}$,\\
with $\widehat{\tau} =  - \widehat{q}_{\mathrm{DistPFN}} \,\log(\widehat{p}_\beta) 
- (1-\widehat{q}_{\mathrm{DistPFN}}) \,\log(1-\widehat{p}_\beta)$, cf.~\eqref{eq:qtilde} and \eqref{eq:CE}.
\item AC/BB: Regarding $\widehat{q}_{\mathrm{AC}}$ see \citet[][Appendix~A.1]{tasche2019confidence}. There AC was called 
`Adjusted Classify and Count (ACC)'. The classifier deployed for AC is defined by \eqref{eq:BayesClassifier} for $
\widehat{P}_\beta[Y=1\,|\,X]$. 
\item MLE/EM: Regarding $\widehat{q}_{\mathrm{MLE}}$ see \citet[][Appendix~A.2.3]{tasche2019confidence}.
\item Oracle: $\widehat{q}_{\mathrm{Oracle}} = q$.
\end{itemize}
\end{itemize}
Tables~\ref{tab:qweak} and \ref{tab:qstrong} above show the target prior class probabilities $\widehat{q}$
calculated with these methods while the experiment was performed. 
The numbers displayed are averages over $r=25$ simulation runs.
Under both shift scenarios, Adjusted Count (AC/BB) and MLE/EM-Algorithm clearly deliver much better estimates of the 
test population prior class probabilities than DistPFN and DistPFN-T, even if their average absolute deviations
from the test population priors are slightly smaller than the corresponding average absolute deviations of AC/BB and 
MLE/EM when there is no shift.
\begin{itemize}
\item For each $\beta$ and each of the six adaptation methods, an estimate $\widehat{Q}[Y=1\,|\,X]$ is calculated on 
$\mathcal{D}_{\mathrm{test}}$ by means of
\eqref{eq:correct}, with the target prior class probability $\widehat{q}$ from the previous step:
\begin{equation}
\widehat{Q}[Y=1\,|\,X=x'_j] \ = \ \frac{\frac{\widehat{q}}{\widehat{p}_\beta}\,
\widehat{P}_\beta[Y=1\,|\,X=x'_j]}{\frac{\widehat{q}}{\widehat{p}_\beta}\,
\widehat{P}_\beta[Y=1\,|\,X=x'_j] + \frac{1-\widehat{q}}{1-\widehat{p}_\beta}\,
\bigl(1-\widehat{P}_\beta[Y=1\,|\,X=x'_j]\bigr)}.
\end{equation}
\item For each $\beta$ and each of the six adaptation methods, estimates of accuracy and true calibration error 
\citep[TCE,][]{roelofs2022CalError} are calculated on $\mathcal{D}_{\mathrm{test}}$:
\begin{itemize}
\item Accuracy: $\widehat{ACC} = \frac{1}{N_{\mathrm{test}}} \sum_{j=1}^{N_{\mathrm{test}}} 
\delta_{y'_j}\bigl(\widehat{y}_j\bigr)$, with $\widehat{y}_j \ = \ \begin{cases}
1, & \text{if} \ \widehat{Q}[Y=1\,|\,X=x'_j] > 1/2\\
0, & \text{if} \ \widehat{Q}[Y=1\,|\,X=x'_j] \le 1/2,
\end{cases}$ being an approximate Bayes classifier, cf.~\eqref{eq:BayesClassifier}.
\item TCE: 	$\widehat{TCE} = \frac{1}{N_{\mathrm{test}}} \sum_{i=j}^{N_{\mathrm{test}}}
					\Big|Q[Y=1\,|\,X=x'_j] - \widehat{Q}[Y=1\,|\,X=x'_j]\Big|$, with	$Q[Y=1\,|\,X]$ defined
					by \eqref{eq:Qpost}.			
\end{itemize}
\end{itemize}
The population test TCE is $0$ by definition. Assuming the binormal model of Section~\ref{se:binormal},
the population test accuracy can be computed as
\begin{equation}
ACC \ =\ q\, \Phi\left(\frac{\mu_1-\mu_0}{2\,\sigma} - 
\frac{\sigma}{\mu_1-\mu_0} \log\left(\frac{1-q}{q}\right)\right)
	+ (1-q)\, \Phi\left(\frac{\mu_1-\mu_0}{2\,\sigma} + 
	\frac{\sigma}{\mu_1-\mu_0} \log\left(\frac{1-q}{q}\right)\right).
	\label{eq:ACC} 
\end{equation}
Under the weak shift scenario, the value of the test population accuracy is $ACC = 0.7754$
while the value under the strong shift scenario is $ACC = 0.8485$. The fact that the value
of the accuracy differs for the two scenarios reflects the general dependence of accuracy on
the prior class probabilities.

For each each $\beta$ and each of the six adaptation methods, the estimates $\widehat{ACC}$ and 
$\widehat{TCE}$ on the test dataset were averaged over the $r=25$ simulation runs.
The average estimates $\widehat{ACC}$ together with their average absolute deviations from the 
test population accuracy are shown in Table~\ref{tab:ACCweak} for the weak shift scenario and 
in Table~\ref{tab:ACCstrong} for the strong shift scenario.
The average estimates $\widehat{TCE}$ together with their standard deviations are displayed 
in Table~\ref{tab:TCEweak} for the weak shift scenario and in Table~\ref{tab:TCEstrong} for the strong shift scenario.

\begin{table}[ht]
\centering
\caption{Weak shift scenario: Accuracy on test dataset. Test population accuracy 
according to \eqref{eq:ACC}: $ACC = 0.7754$.
Unlabelled rows show the average absolute deviation of the value in the previous row from $ACC$.} 
\label{tab:ACCweak}
\begin{tabular}{|l|r|r|r|r|r|r|r|r|}
  \hline
 & No shift & Shift 1 & Shift 2 & Shift 3 & Shift 4 & Shift 5 & Shift 6 & Shift 7 \\ 
  \hline
$\qquad \beta =$ & -1.0000 & -0.5000 & 0.0000 & 0.1000 & 0.5000 & 1.0000 & 2.0000 & 5.0000 \\ 
   \hline\hline
Unadapted & 0.7764 & 0.7762 & 0.7737 & 0.7732 & 0.7703 & 0.7688 & 0.7575 & 0.7107 \\ 
   \hline
 & 0.0092 & 0.0094 & 0.0097 & 0.0107 & 0.0115 & 0.0124 & 0.0186 & 0.0647 \\ 
   \hline
DistPFN & 0.7750 & 0.7763 & 0.7749 & 0.7744 & 0.7728 & 0.7734 & 0.7691 & 0.7498 \\ 
   \hline
 & 0.0092 & 0.0092 & 0.0097 & 0.0090 & 0.0105 & 0.0100 & 0.0128 & 0.0269 \\ 
   \hline
DistPFN-T & 0.7758 & 0.7758 & 0.7752 & 0.7736 & 0.7734 & 0.7733 & 0.7708 & 0.7588 \\ 
   \hline
 & 0.0084 & 0.0086 & 0.0098 & 0.0095 & 0.0101 & 0.0101 & 0.0117 & 0.0182 \\ 
   \hline
AC & 0.7743 & 0.7747 & 0.7750 & 0.7742 & 0.7744 & 0.7748 & 0.7740 & 0.7755 \\ 
   \hline
 & 0.0095 & 0.0085 & 0.0109 & 0.0093 & 0.0093 & 0.0106 & 0.0088 & 0.0102 \\ 
   \hline
MLE & 0.7744 & 0.7752 & 0.7753 & 0.7752 & 0.7736 & 0.7754 & 0.7749 & 0.7752 \\ 
   \hline
 & 0.0089 & 0.0095 & 0.0111 & 0.0101 & 0.0084 & 0.0104 & 0.0090 & 0.0104 \\ 
   \hline
Oracle & 0.7764 & 0.7768 & 0.7768 & 0.7766 & 0.7769 & 0.7759 & 0.7765 & 0.7770 \\ 
   \hline
 & 0.0092 & 0.0093 & 0.0102 & 0.0097 & 0.0100 & 0.0091 & 0.0101 & 0.0100 \\ 
   \hline
\end{tabular}
\end{table}

\begin{table}[ht]
\centering
\caption{Strong sift scenario: Accuracy on test dataset. Test population accuracy
according to \eqref{eq:ACC}: $ACC = 0.8485$.
Unlabelled rows show the average absolute deviation of the value in the previous row from $ACC$.} 
\label{tab:ACCstrong}
\begin{tabular}{|l|r|r|r|r|r|r|r|r|}
  \hline
 & No shift & Shift 1 & Shift 2 & Shift 3 & Shift 4 & Shift 5 & Shift 6 & Shift 7 \\ 
  \hline
$\qquad \beta =$ & -1.0000 & -0.5000 & 0.0000 & 0.1000 & 0.5000 & 1.0000 & 2.0000 & 5.0000 \\ 
   \hline\hline
Unadapted & 0.8465 & 0.8346 & 0.7734 & 0.7566 & 0.6706 & 0.5370 & 0.3069 & 0.2102 \\ 
   \hline
 & 0.0069 & 0.0143 & 0.0752 & 0.0920 & 0.1779 & 0.3116 & 0.5416 & 0.6383 \\ 
   \hline
DistPFN & 0.8467 & 0.8431 & 0.8177 & 0.8105 & 0.7767 & 0.7092 & 0.5313 & 0.3008 \\ 
   \hline
 & 0.0064 & 0.0094 & 0.0310 & 0.0381 & 0.0719 & 0.1393 & 0.3173 & 0.5478 \\ 
   \hline
DistPFN-T & 0.8459 & 0.8355 & 0.8057 & 0.8003 & 0.7758 & 0.7323 & 0.6092 & 0.2777 \\ 
   \hline
 & 0.0071 & 0.0136 & 0.0429 & 0.0482 & 0.0728 & 0.1162 & 0.2394 & 0.5708 \\ 
   \hline
AC & 0.8460 & 0.8450 & 0.8451 & 0.8447 & 0.8429 & 0.8377 & 0.8146 & 0.7193 \\ 
   \hline
 & 0.0075 & 0.0080 & 0.0067 & 0.0074 & 0.0073 & 0.0114 & 0.0348 & 0.1292 \\ 
   \hline
MLE & 0.8462 & 0.8461 & 0.8458 & 0.8460 & 0.8450 & 0.8438 & 0.8423 & 0.8271 \\ 
   \hline
 & 0.0072 & 0.0083 & 0.0063 & 0.0077 & 0.0077 & 0.0075 & 0.0098 & 0.0233 \\ 
   \hline
Oracle & 0.8465 & 0.8468 & 0.8466 & 0.8463 & 0.8472 & 0.8462 & 0.8457 & 0.8401 \\ 
   \hline
 & 0.0069 & 0.0070 & 0.0065 & 0.0078 & 0.0065 & 0.0061 & 0.0067 & 0.0108 \\ 
   \hline
\end{tabular}
\end{table}

\begin{table}[ht]
\centering
\caption{Weak shift scenario: True calibration error (TCE) on test dataset.
Population TCE: $0$. Unlabelled rows show the standard deviation of the value in the previous row.} 
\label{tab:TCEweak}
\begin{tabular}{|l|r|r|r|r|r|r|r|r|}
  \hline
 & No shift & Shift 1 & Shift 2 & Shift 3 & Shift 4 & Shift 5 & Shift 6 & Shift 7 \\ 
  \hline
$\qquad \beta =$ & -1.0000 & -0.5000 & 0.0000 & 0.1000 & 0.5000 & 1.0000 & 2.0000 & 5.0000 \\ 
   \hline\hline
Unadapted & 0.0113 & 0.0161 & 0.0302 & 0.0351 & 0.0489 & 0.0596 & 0.0926 & 0.1834 \\ 
   \hline
 & 0.0062 & 0.0080 & 0.0067 & 0.0072 & 0.0077 & 0.0083 & 0.0087 & 0.0074 \\ 
   \hline
DistPFN & 0.0149 & 0.0173 & 0.0196 & 0.0236 & 0.0326 & 0.0354 & 0.0569 & 0.1152 \\ 
   \hline
 & 0.0083 & 0.0090 & 0.0119 & 0.0119 & 0.0136 & 0.0136 & 0.0146 & 0.0122 \\ 
   \hline
DistPFN-T & 0.0159 & 0.0178 & 0.0220 & 0.0254 & 0.0326 & 0.0338 & 0.0495 & 0.0917 \\ 
   \hline
 & 0.0077 & 0.0102 & 0.0109 & 0.0109 & 0.0119 & 0.0117 & 0.0125 & 0.0116 \\ 
   \hline
AC & 0.0254 & 0.0322 & 0.0194 & 0.0258 & 0.0258 & 0.0249 & 0.0235 & 0.0310 \\ 
   \hline
 & 0.0158 & 0.0209 & 0.0172 & 0.0161 & 0.0177 & 0.0174 & 0.0142 & 0.0190 \\ 
   \hline
MLE & 0.0227 & 0.0281 & 0.0190 & 0.0216 & 0.0227 & 0.0228 & 0.0221 & 0.0255 \\ 
   \hline
 & 0.0142 & 0.0164 & 0.0171 & 0.0140 & 0.0135 & 0.0169 & 0.0134 & 0.0163 \\ 
   \hline
Oracle & 0.0113 & 0.0117 & 0.0084 & 0.0094 & 0.0102 & 0.0115 & 0.0097 & 0.0125 \\ 
   \hline
 & 0.0062 & 0.0058 & 0.0056 & 0.0050 & 0.0042 & 0.0070 & 0.0054 & 0.0066 \\ 
   \hline
\end{tabular}
\end{table}

\begin{table}[ht]
\centering
\caption{Strong shift scenario: True calibration error (TCE) on test dataset.
Population TCE: $0$. Unlabelled rows show the standard deviation of the value in the previous row.} 
\label{tab:TCEstrong}
\begin{tabular}{|l|r|r|r|r|r|r|r|r|}
  \hline
 & No shift & Shift 1 & Shift 2 & Shift 3 & Shift 4 & Shift 5 & Shift 6 & Shift 7 \\ 
  \hline
$\qquad \beta =$ & -1.0000 & -0.5000 & 0.0000 & 0.1000 & 0.5000 & 1.0000 & 2.0000 & 5.0000 \\ 
   \hline\hline
Unadapted & 0.0099 & 0.0837 & 0.1855 & 0.2051 & 0.2956 & 0.4097 & 0.6036 & 0.7443 \\ 
   \hline
 & 0.0043 & 0.0057 & 0.0089 & 0.0116 & 0.0105 & 0.0119 & 0.0139 & 0.0142 \\ 
   \hline
DistPFN & 0.0131 & 0.0526 & 0.1166 & 0.1268 & 0.1818 & 0.2578 & 0.4130 & 0.6133 \\ 
   \hline
 & 0.0048 & 0.0090 & 0.0139 & 0.0172 & 0.0145 & 0.0158 & 0.0261 & 0.0509 \\ 
   \hline
DistPFN-T & 0.0237 & 0.0798 & 0.1361 & 0.1436 & 0.1827 & 0.2324 & 0.3483 & 0.6587 \\ 
   \hline
 & 0.0125 & 0.0091 & 0.0123 & 0.0151 & 0.0122 & 0.0132 & 0.0273 & 0.0863 \\ 
   \hline
AC & 0.0221 & 0.0192 & 0.0252 & 0.0245 & 0.0304 & 0.0561 & 0.1281 & 0.2691 \\ 
   \hline
 & 0.0148 & 0.0114 & 0.0155 & 0.0213 & 0.0245 & 0.0389 & 0.0764 & 0.1654 \\ 
   \hline
MLE & 0.0221 & 0.0179 & 0.0210 & 0.0191 & 0.0175 & 0.0233 & 0.0357 & 0.0687 \\ 
   \hline
 & 0.0101 & 0.0089 & 0.0104 & 0.0151 & 0.0150 & 0.0166 & 0.0279 & 0.0623 \\ 
   \hline
Oracle & 0.0099 & 0.0085 & 0.0087 & 0.0076 & 0.0074 & 0.0088 & 0.0151 & 0.0270 \\ 
   \hline
 & 0.0043 & 0.0056 & 0.0038 & 0.0037 & 0.0043 & 0.0070 & 0.0082 & 0.0250 \\ 
   \hline
\end{tabular}
\end{table}

\subsection{Discussion}
\label{se:discuss}

Under the weak shift scenario as specified in Section~\ref{se:binormal}, the
rows Unadapted, DistPFN, DistPFN-T and Oracle of Table~\ref{tab:ACCweak} above 
broadly concur with Table~7 `Comparison with oracle' of \citet{LeeMitigatingLabelShift2026} in that the displayed
accuracies for DistPFN and DistPFN-T are slightly higher than the accuracies for  Unadapted\footnote{%
`Unadapted' should be compared with TabPFN-v2 of \citet{LeeMitigatingLabelShift2026} where the output
is not adapted for label shift either.}
and slightly lower than the accuracies for `Oracle'. While in Table~7 of \citet{LeeMitigatingLabelShift2026}
for the strongest shifts (with $\beta \in \{2.0, 5.0\}$) the difference between the accuracies 
for DistPFN and DistPFN-T on the one hand and the accuracies for Oracle on the other hand 
is rather small, it is marked
if still small in Table~\ref{tab:ACCweak} above. Observe that the average absolute deviations from
the test population accuracy 
shown in  Table~\ref{tab:ACCweak} for all the six methods are small and quite close to each other\footnote{%
The error ranges shown in Table~5 of \citet{LeeMitigatingLabelShift2026} are smaller than the
average absolute deviations displayed in Tables~\ref{tab:ACCweak} and \ref{tab:ACCstrong}, presumably
as a consequence of the additional averaging over 253 datasets.}, 
with the exception of the average absolute deviation of `Unadapted' 
in the presence of the strongest shift ($\beta = 5$). The biased average estimates of the test prior class probabilities
by DistPFN and DistPFN-T according to Table~\ref{tab:qweak} above do not appear to strongly impact 
the accuracy estimates under the weak shift scenario.

Table~8 `Comparison with label shift methods' of \citet{LeeMitigatingLabelShift2026} is less informative
than \citeauthor{LeeMitigatingLabelShift2026}'s Table~7 in so far as only accuracies averaged over six
label shift strengths are displayed. All the same, Table~8 of \citet{LeeMitigatingLabelShift2026}
broadly concurs with the rows DistPFN, DistPFN-T, AC/BB and MLE/EM of Table~\ref{tab:ACCweak} above in that 
the displayed accuracies are very close to each other for all shifts but `no shift', with
a small advantage for DistPFN and DistPFN-T compared to AC/BB and MLE/EM at `no shift'.

Also Table~14 `ECE and Precision' of \citet{LeeMitigatingLabelShift2026} is less informative
than \citeauthor{LeeMitigatingLabelShift2026}'s Table~7 in so far as this time only results
for two strengths of shift (with $\beta \in \{2.0, 5.0\}$) are shown. Moreover, no results
for the Black Box, EM or Oracle methods are shown. Nonetheless, Comparison of the ECE column of Table~14 with
the TCE values for the Unadapted, DistPFN and DistPFN-T methods from Table~\ref{tab:TCEweak} 
above reveals good agreement on the ranking and the magnitudes of the calibration errors. 
Regrettably, it is left to the reader to guess if the better performance of AC/BB and MLE/EM in terms of TCE 
compared to DistPFN and DistPFN-T as recorded in Table~\ref{tab:TCEweak} above would also have been
reflected in a version of Table~14 of \citet{LeeMitigatingLabelShift2026} enriched with ECE results for the Black Box
and EM methods.

So far all comparisons between the experiments of \citet{LeeMitigatingLabelShift2026} and
the simulation experiment of Section~\ref{se:Monte} above were between averages of results over
253 datasets \citep[][Section~5.1]{LeeMitigatingLabelShift2026} and results from the weak shift scenario
as defined in this note. The dataset characterics recorded in Tables~H.1 to H.4 of \citet{LeeMitigatingLabelShift2026}
suggest that \citeauthor{LeeMitigatingLabelShift2026}'s 253 datasets incur a whole range of label shifts
including weak, moderate and strong shift. As established so far, overall there is good agreement
between the averaged results of \citet{LeeMitigatingLabelShift2026} and the results from this note
for the weak shift scenario. This observation suggests that the findings of \citet{LeeMitigatingLabelShift2026}
to a large extent reflect a weak or moderate shift scenario.

In constrast, according to Tables~\ref{tab:ACCstrong} and \ref{tab:TCEstrong} above 
the DistPFN and DistPFN-T adjustments give rather poor accuracies and TCEs under the strong shift
scenario even for the relatively mild shifts with $\beta \in \{-0.5, 0, 0.1\}$ when compared to
the accuracies and TCEs for the AC/BB, MLE/EM and Oracle adjustments.
Despite being applied to an estimate of the training posterior class probabilities with a very low TCE (see the 
`no shift' column of Table~\ref{tab:TCEstrong}), the accuracies for DistPFN and DistPFN-T under the
strong shifts with $\beta \in \{0.5, 1.0, 2.0, 5.0\}$ do not even outdo the trivial lower bound of $0.8$
for the optimal accuracy according to \eqref{eq:lower}. For these shifts, the accuracy and TCE achieved
with MLE/EM are still rather close to the Oracle accuracy and TCE. AC/BB performs less well than MLE/EM but
still much better than DistPFN and DistPFN-T. 

The poor performance of DistPFN and DistPFN-T under
the strong shift scenario was most likely caused by the poor test prior class estimates
the two methods produced according to Table~\ref{tab:qstrong} above. For subsequently, 
the poor test prior class estimates
were used to transform the training posterior estimates according to \eqref{eq:DistPFN} and
\eqref{eq:DistPFNT}, with serious miscalibration being the consequence. 

More specifically, Table~\ref{tab:qstrong} shows that the target prior class probabilities 
produced by DistPFN and DistPFN-T
were for most shifts much closer to the training prior class probabilities (row `Unadapted')
than to the population test class probabilities.
Furthermore, for all shift strengths, by construction of the training population prior class probabilities 
\citep[see \eqref{eq:Ptrain} above or Section~4.4 of][]{LeeMitigatingLabelShift2026}
the test minority class is the training majority class and the ratio of the corresponding prior probabilities
is the minimum of all test-training prior class probability ratios.
 Therefore, by \eqref{eq:second} from Appendix~\ref{se:dominance} the test
posterior minority class probabilities were considerably overestimated with the  
training posterior probabilities of the same class after adjustment with DistPFN and DistPFN-T. The overestimation
entailed large false positive rates on the test majority class $0$ and consequently too low accuracies for
the strong shifts as evidenced by Table~\ref{tab:ACCstrong}.

How to explain that the poor performance of DistPFN and DistPFN-T under
the strong shift scenario as specified by \eqref{eq:Ptrain} with $q=0.2$ cannot be forecast from 
the experimental results reported in \citet{LeeMitigatingLabelShift2026}?
\citet{LeeMitigatingLabelShift2026} used `Inverse-frequency-based oversampling' to generate
both class imbalance on the training datasets and label shift between the training and the test datasets.
However, while by design `Inverse-frequency-based oversampling' can generate both weak and strong class imbalance 
on the training dataset it does predominantly generate weak or moderate label shift if the test dataset is
only weakly imbalanced in the first place.

A large portion of the test 253 datasets\footnote{%
According to \citet[][Section~4]{LeeMitigatingLabelShift2026} the test datasets are kept unchanged while 
the training datasets are modified through resampling. The statement 
``we construct synthetic variants by modifying the test set
while keeping the training set fixed'' in Section~5.1 of \citet{LeeMitigatingLabelShift2026} seems to 
be erroneous.} involved in the experiment of \citet[][cf.~Fig.~6]{LeeMitigatingLabelShift2026} 
appears to be weakly or moderately imbalanced only. This observation supports the previous conclusion 
that the findings of \citet{LeeMitigatingLabelShift2026} may be valid for weak or moderate label shift but
not necessarily for strong label shift.

\section{Conclusions}
\label{se:conclusions}

The results of the simulation experiment described and analysed in Section~\ref{se:experiment} show
that the findings of \citet{LeeMitigatingLabelShift2026} are plausible for scenarios of weak or moderate
label shift. As explained in Section~\ref{se:discuss}, \citeauthor{LeeMitigatingLabelShift2026}'s design for the
training datasets appears to have given insufficient weight to the generation of strong label shift 
between the training and test datasets.  As a consequence, only data supporting the claimed
``substantial improvements'' \citet[][Abstract]{LeeMitigatingLabelShift2026} by the deployment of the DistPFN 
and DistPFN-T methods for mitigating label shift were reported in \citeauthor{LeeMitigatingLabelShift2026}'s paper.

However, the replication study documented in this note produced results 
(see Tables~\ref{tab:qstrong}, \ref{tab:ACCstrong} and \ref{tab:TCEstrong} above) that put 
the effectiveness of DistPFN  and DistPFN-T for mitigating strong label shift into question.
For this reason, to avoid the risk of insufficient mitigation of label shift I do not recommend DistPFN  and DistPFN-T 
for the adaptation of posterior class probabilities to label shift. Given the effectiveness of prior-data fitted networks 
(PFN) in producing calibrated posterior predictive distributions, the EM algorithm of \citet{saerens2002adjusting}
provides a suitable alternative, at the price of a slightly higher computational effort than for DistPFN  and DistPFN-T.

\appendix

\section{Appendix: Posterior class probability dominance under label shift}
\label{se:dominance} 

\citet[][Section~III.A]{mcdowell2026correcting} considered the situation where in a binary classification
setting a posterior class probability $P[X=1\,|\,X]$ was learnt on a training dataset in which $Y=1$ was the
minority class with $P[Y=1] < 1/2$. They found then that on a balanced dataset with $Q[Y=1] = 1/2$ under a test 
distribution $Q$ the learnt posterior $P[X=1\,|\,X]$ was significantly undercalibrated, i.e.\ the 
predicted class probabilities were smaller than the related observed class frequencies 
\citep[][Fig.~2]{mcdowell2026correcting}. The authors commented that ``In the balanced setting 
[with $P[Y=1] = 1/2$ in the notation of this note], we see that the model is
well-calibrated, but as the data becomes imbalanced [i.e.\ $P[Y=1] < 1/2$], the model becomes increasingly 
majority-biased''. 

The comment of \citet{LeeMitigatingLabelShift2026}, quoted at the end
of Section~\ref{se:intro}, that ``We observe that
TabPFN tends to overfit to the majority class in the training
dataset (i.e., majority-class bias), resulting in poor performance when the class distribution 
in the test dataset differs'' also seems to point to the issue identified by 
\citet{mcdowell2026correcting}.

Neither \citet{mcdowell2026correcting} nor \citet{LeeMitigatingLabelShift2026} were fully clear 
about what they meant to say with the terms `majority-bias' and `majority-class bias' respectively. 
\citet{mcdowell2026correcting} even seemed not to be aware of the presence of label shift in their experiment.
The following results help to give a precise meaning to majority-bias in the contexts described by
\citet[][Section~III.A]{mcdowell2026correcting} and \citet{LeeMitigatingLabelShift2026}.

\begin{subequations}
\begin{proposition}\label{pr:underest}
Let $P$ and $Q$ be two distributions of a pair $(X,Y)$ of a feature variable $X$ with values in $\mathcal{X}$
and a label variable $Y$ with values in $\mathcal{Y}_C = \{0, \ldots, C\}$. Assume that $P[Y=y]  > 0$ for all 
$y\in \mathcal{Y}_C$ and that $Q$ is related to $P$ through label shift in the sense of
Definition~\ref{de:LS} above.\\
Then it holds true that 
\begin{enumerate}[(i)]
\item\label{it:i} $\frac{Q[Y=y^\ast]}{P[Y=y^\ast]} \ge \frac{Q[Y=y]}{P[Y=y]}$ for a fixed $y^\ast \in \mathcal{Y}_C$ and
all $y\in \mathcal{Y}_C$ implies 
\begin{equation}\label{eq:dom}
Q[Y=y^\ast\,|\,X] \ \ge \ P[Y=y^\ast\,|\,X], \qquad \text{and}
\end{equation}
\item\label{it:ii} $\frac{Q[Y=y^\ast]}{P[Y=y^\ast]} \le \frac{Q[Y=y]}{P[Y=y]}$ for a fixed $y^\ast \in \mathcal{Y}_C$ and
all $y\in \mathcal{Y}_C$ implies 
\begin{equation}\label{eq:isdom}
Q[Y=y^\ast\,|\,X] \ \le \ P[Y=y^\ast\,|\,X].
\end{equation}
\end{enumerate}
\end{proposition}
\end{subequations}

As a consequence of Proposition~\ref{pr:underest} there is at least one class for which the
training posterior class probability underestimates the test posterior class probability for all realistions of
the features,  and there is at least one class for which the
training posterior class probability globally overestimates the test posterior class probability.

Observe that $\frac{Q[Y=y^\ast]}{P[Y=y^\ast]} \ge \frac{Q[Y=y]}{P[Y=y]}$ for all $y\in\mathcal{Y}_C$ does not imply
that $y^\ast$ is a majority class under $P$ or $Q$ (in the sense of $P[Y=y^\ast]$ or $Q[Y=y^\ast]$ respectively
being greater than all other class prior probabilities). This suggests that calibration issues
of training posterior class probabilities on test datasets 
are to a lesser degree matters of `majority bias' or `minority bias' on the training dataset but
rather caused by particularly large or small values of the test-training prior ratios $\frac{Q[Y=y]}{P[Y=y]}$. 

\textbf{Proof of Proposition~\ref{pr:underest}.}
Regarding (\ref{it:i}), note that $Q[Y=y^\ast] > 0$ because $Q[Y=y^\ast] = 0$ would imply 
$\sum_{y=1}^C Q[Y=y] = 0$, in contradiction to
the fact that $Q[Y=y]$, $y=0,\ldots, C$, is a probability distribution on $\mathcal{Y}_C$. 
Therefore, the posterior correction formula
for label shift \citep[][Eq.~(2.4) and \eqref{eq:correct} in this note]{saerens2002adjusting} implies
\begin{subequations}
\begin{align}
Q[Y=y^\ast\,|\,X] & = \frac{\frac{Q[Y=y^\ast]}{P[Y=y^\ast]}\,P[Y=y^\ast\,|\,X]}
{\sum_{y=1}^C \frac{Q[Y=y]}{P[Y=y]}\,P[Y=y\,|\,X]}\label{eq:first}\\
& = \frac{\frac{Q[Y=y^\ast]}{P[Y=y^\ast]}\,P[Y=y^\ast\,|\,X]}
{\frac{Q[Y=y^\ast]}{P[Y=y^\ast]} - 
\sum_{y=1, y \neq y^\ast}^C \left(\frac{Q[Y=y^\ast]}{P[Y=y^\ast]} 
		- \frac{Q[Y=y]}{P[Y=y]}\right) P[Y=y\,|\,X]} \notag\\
& \ge P[Y=y^\ast\,|\,X],\notag
\end{align}
since $\sum_{y=1, y \neq y^\ast}^C \left(\frac{Q[Y=y^\ast]}{P[Y=y^\ast]} 
		- \frac{Q[Y=y]}{P[Y=y]}\right) P[Y=y\,|\,X] \ge 0$.\\
With regard to (\ref{it:ii}), in case  $Q[Y=y^\ast] = 0$ Eq.~\eqref{eq:first} implies \eqref{eq:isdom} thanks
to $P[Y=y^\ast\,|\,X] \ge 0$. In case $Q[Y=y^\ast] > 0$ Eq.~\eqref{eq:first} implies
\begin{equation}\label{eq:second}
\begin{split}
Q[Y=y^\ast\,|\,X] & = \frac{\frac{Q[Y=y^\ast]}{P[Y=y^\ast]}\,P[Y=y^\ast\,|\,X]}
{\frac{Q[Y=y^\ast]}{P[Y=y^\ast]} + 
\sum_{y=1, y \neq y^\ast}^C \left(\frac{Q[Y=y]}{P[Y=y]} - \frac{Q[Y=y^\ast]}{P[Y=y^\ast]}\right) P[Y=y\,|\,X]} \\
& \le P[Y=y^\ast\,|\,X],
\end{split}
\end{equation}
\end{subequations}
since $\sum_{y=1, y \neq y^\ast}^C \left(\frac{Q[Y=y]}{P[Y=y]} - 
	\frac{Q[Y=y^\ast]}{P[Y=y^\ast]}\right) P[Y=y\,|\,X] \ge 0$.
\hfill\qed

\begin{corollary}\label{co:underest}
In the setting of Proposition~\ref{pr:underest}, consider the binary case, i.e.~assume $C=1$.
Then  $Q[Y=y^\ast] \ge P[Y=y^\ast]$ holds true if and only if $Q[Y=y^\ast\,|\,X] \ge P[Y=y^\ast\,|\,X]$ is true.
\end{corollary}

\textbf{Proof of Corollary~\ref{co:underest}.}
Thanks to 
$Q[Y=1-y^\ast] = 1 - Q[Y=y^\ast]$ and
$P[Y=1-y^\ast] = 1 - P[Y=y^\ast]$,
the inequalities $Q[Y=y^\ast] \ge P[Y=y^\ast]$ and 
\begin{equation*}
\frac{Q[Y=y^\ast]}{P[Y=y^\ast]} \ \ge \ \frac{Q[Y=1-y^\ast]}{P[Y=1-y^\ast]}
\end{equation*} 
are equivalent. The assertion therefore follows from Proposition~\ref{pr:underest}.
\hfill\qed

In the imbalanced setting of the experiment described in \citet[][Section~III.A]{mcdowell2026correcting},
it holds that $Q[Y=1] = 1/2 > P[y=1]$ and therefore, $Q[Y=1\,|\,X] \ge P[Y=1\,|\,X]$ follows by 
Corollary~\ref{co:underest}. This explains the undercalibration of the training
posterior class probabilities $P[Y=1\,|\,X]$ on the test dataset as observed in Fig.~2 of 
\citet{mcdowell2026correcting}.  The above-mentioned comment 
by \citet{LeeMitigatingLabelShift2026} might refer  to the opposite setting where the training prior probability
$P[Y=1]$ is greater than the test prior probability $Q[Y=1]$. If so, Corollary~\ref{co:underest} again is
applicable, with the conclusion that the training
posterior class probabilities $P[Y=1\,|\,X]$ on the test dataset are overcalibrated -- and need an adjustment.

\section{Appendix: Majority-class bias in the training dataset}
\label{se:between}

Another comment of \citet{LeeMitigatingLabelShift2026}, also quoted at the end
of Section~\ref{se:intro} above, reads ``As shown in Table~1 and Figure~1 [of
\citet{LeeMitigatingLabelShift2026}], TabPFN-v2 \citep{hollmann2025accurate} exhibits a strong majority-class
bias, making incorrect predictions even when trained and
tested on the same dataset''.

Indeed, Figure~1 of \citet{LeeMitigatingLabelShift2026} suggests that applying the DistPFN adjustment to 
the posterior estimate $\hat{P}[Y=1\,|\,X]$ on the training dataset increased the accuracy observed for the same dataset. 
Hence the posterior estimate must have been miscalibrated before the application of the adjustment, with the consequence
of a majority-class bias. According to Table~1 of \citet{LeeMitigatingLabelShift2026} there was a probability 
$P\bigl[\hat{P}[Y=1\,|\,X] \le 1/2\bigr] = 0.983$ to predict
$y = 0$, much greater than the true probability $P[Y=0]=0.872$ of $y=0$.
The before-DistPFN accuracy was $0.885$ and as such hardly greater than the lower bound $P[Y=0]=0.872$
of the Bayes accuracy according to \eqref{eq:lower}. Meanwhile the post-DistPFN accuracy improved somewhat 
with a value of $0.919$.

How could deployment of DistPFN improve the calibration of the posterior estimate?
Let us asume that $\hat{P}[Y=1\,|\,X]$ was miscalibrated in such a way that
$E_P\bigl[\hat{P}[Y=1\,|\,X]\bigr] = p_{\mathrm{DistPFN}} > P[Y=1] =p = 0.128$. 
As an application of the DistPFN posterior correction formula \eqref{eq:DistPFN}, define the new posterior
estimate $\hat{P}_{\mathrm{DistPFN}}[Y=1\,|\,X]$ by
\begin{equation*}
\hat{P}_{\mathrm{DistPFN}}[Y=1\,|\,X]\ = \ \frac{\frac{p_{\mathrm{DistPFN}}}{p} \hat{P}[Y=1\,|\,X]}
{\frac{p_{\mathrm{DistPFN}}}{p} \hat{P}[Y=1\,|\,X] + 
\frac{1-p_{\mathrm{DistPFN}}}{1-p} (1-\hat{P}[Y=1\,|\,X])}.
\end{equation*}
Corollary~\ref{co:underest} then implies $\hat{P}_{\mathrm{DistPFN}}[Y=1\,|\,X] \ge \hat{P}[Y=1\,|\,X]$ 
which suggests that $\hat{P}[Y=1\,|\,X]$ was undercalibrated. Anyway, it follows that
\begin{equation*}
P\bigl[\hat{P}_{\mathrm{DistPFN}}[Y=1\,|\,X]  \le 1/2\bigr]\ \le\ P\bigl[\hat{P}[Y=1\,|\,X] \le 1/2\bigr] = 0.983.
\end{equation*}
Indeed, Table~1 of \citet{LeeMitigatingLabelShift2026} shows that
\begin{equation*}
P\bigl[\hat{P}_{\mathrm{DistPFN}}[Y=1\,|\,X]  \le 1/2\bigr] = 0.841 < P\bigl[\hat{P}[Y=1\,|\,X] \le 1/2\bigr] = 0.983,
\end{equation*}
which supports the assumption $p_{\mathrm{DistPFN}} > p$.
Since the accuracy was greater when $\hat{P}_{\mathrm{DistPFN}}[Y=1\,|\,X]$ was deployed it follows
that the calibration of $\hat{P}_{\mathrm{DistPFN}}[Y=1\,|\,X]$ was better than the calibration of $\hat{P}[Y=1\,|\,X]$.
Thus, Corollary~\ref{co:underest} could be an explanation of the `same dataset' effectiveness of DistPFN as suggested
by Table~1 and Figure~1 of \citet{LeeMitigatingLabelShift2026}.

Recall that this explanation is based on the assumption $E_P\bigl[\hat{P}[Y=1\,|\,X]\bigr] > P[Y=1]$ 
which is not very likely to hold true if $\hat{P}[Y=1\,|\,X]$ was indeed undercalibrated. Thus the observed 
`same dataset' effectiveness of DistPFN in this case might be a lucky strike.

\bibliographystyle{plainnat}
\bibliography{/home/dirk/Transfer2HP/Literature}
\addcontentsline{toc}{section}{References}

\end{document}